\documentclass[10pt,twocolumn,letterpaper]{article}

\usepackage[pagenumbers]{cvpr}
\usepackage{multirow}
\usepackage{colortbl}
\usepackage{float}
\definecolor{cvprblue}{rgb}{0.21,0.49,0.74}
\usepackage[hidelinks,breaklinks]{hyperref}

\def\confName{CVPR}
\def\confYear{2027}
\graphicspath{{figures/}}

\definecolor{rank1}{HTML}{2F9E44}
\definecolor{rank2}{HTML}{A6DDB2}
\definecolor{rank3}{HTML}{DFF3E3}
\newcommand{\first}[1]{\cellcolor{rank1}\textcolor{white}{\textbf{#1}}}
\newcommand{\second}[1]{\cellcolor{rank2}#1}
\newcommand{\third}[1]{\cellcolor{rank3}#1}
\newcommand{\method}{RAWD}
\newcommand{\pdms}{PDMS}
\newcommand{\pp}{\,pp}
\newcommand{\pmstd}[2]{#1\,{\scriptsize$\pm$\,#2}}

\title{Knowing Is Not Doing: Reducing the Knowing--Doing Gap of \\ Driving VLAs with Attention-Guided Distillation}
\author{
    Shamoun Gergi$^{1,2}$ \quad
    Truls Nyberg$^{1,2}$ \quad
    Yunus Emre Sahin$^{2}$ \quad
    Olov Andersson$^{1}$ \\[0.5em]
    $^{1}$KTH Royal Institute of Technology \qquad
    $^{2}$TRATON Group R\&D
}

\begin{document}
\maketitle

\begin{abstract}
Recent driving vision-language-action models (VLAs) are trained to predict explicit spatiotemporal information about their surroundings. However, our analysis reveals that this knowledge does not always translate into safe actions. For example, in roughly one-third of Qwen-Drive’s NAVSIM navtest collisions, its planned trajectory intersects its own forecasts of surrounding vehicles. This suggests that the VLA's scene representation contains collision-relevant information that its action expert does not reliably act on. We demonstrate this \textbf{knowing-doing gap} for two recent VLAs with different types of spatiotemporal knowledge, namely Qwen-Drive and DriveVLA-W0. To address the gap, we introduce \method{} (\textbf{R}eweighted \textbf{A}ttention \textbf{W}ith self-\textbf{D}istillation). During training, a teacher network increases the action expert’s attention to hazard tokens identified by the model itself. A student learns to reproduce this behavior, so that the model can be deployed without additional inference cost. On NAVSIM \textit{navtest}, \method{} reduces collisions by 29\% for Qwen-Drive and 27\% for DriveVLA-W0, while reducing time-to-collision violations by 25\% and 19\% respectively. In contrast, plain trajectory-imitation fine-tuning on the same data reduces neither. The gains transfer zero-shot to nuReasoning, reducing agent collisions by 13\% and 8\%, and to closed-loop evaluation on held-out AlpaSim \textit{PAI-AV} scenes, reducing time-to-collision infractions by 7\% and 10\%. Additionally, supervision based on ground-truth perception yields smaller collision reductions than supervision guided by the model’s explicit spatiotemporal knowledge. Project page: \href{https://gergi.tech/rawd}
     {\textcolor{cvprblue}{https://gergi.tech/rawd}}.

\end{abstract}

\begin{figure}[!t]
  \centering
  \includegraphics[width=\linewidth]{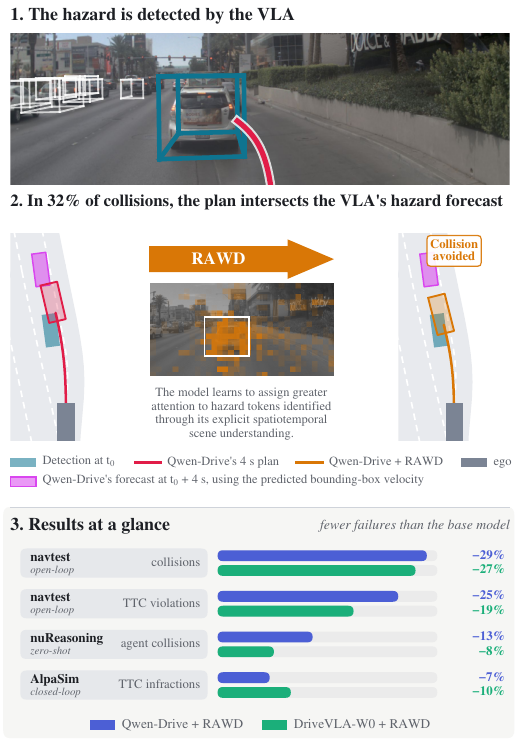}
    \caption{\textbf{The knowing--doing gap.} (1) The vehicle ahead is detected by the VLA’s perception head. (2) The planned trajectory intersects the VLA’s own forecast of the vehicle ahead. \method{} trains the action expert to increase the attention on hazard tokens, extracted from the model’s explicit spatiotemporal scene understanding. (3) Across two VLAs and three benchmarks, \method{} reduces failures relative to the base models (\cref{sec:exp}).}
  \label{fig:gap}
\end{figure}

\section{Introduction}
\label{sec:intro}

End-to-end driving models are moving from task-specific networks~\cite{hu2023uniad,jiang2023vad,chitta2023transfuser}
to vision-language-action models (VLAs) that reuse a pretrained vision-language backbone with an action decoder~\cite{kim2024openvla, black2024pi0, zhou2025autovla, li2025recogdrive, alpamayo2025, qwendrive2026, li2025drivevlaw0}. Recent VLA models carry spatiotemporal knowledge of the scene through a 3D perception head ~\cite{qwendrive2026}, or a world model that predicts the next frame~\cite{li2025drivevlaw0}. This motivates a question that, to our knowledge, has not previously been examined at benchmark scale: \emph{Do driving VLAs fail because they lack knowledge of a hazard, or because they fail to translate that knowledge into safe actions?} We find that, in many collision cases, the models encode spatiotemporal information about the hazard but fail to act accordingly. Our analysis therefore examines the \textit{knowing-doing} gap between a model’s \textit{spatiotemporal} knowledge of the scene and its actions, complementing prior work on the gap between language rationales and driving actions~\cite{renz2025simlingo}.

We study two recent open-source VLAs that both decode actions with a flow-matching expert~\cite{lipman2023flow} attending to the
VLM's key--value cache, but carry explicit knowledge about the scene in different ways. Qwen-Drive~\cite{qwendrive2026} has a BEV perception head, and DriveVLA-W0~\cite{li2025drivevlaw0} has a world model. For both models, we observe the same phenomenon in NAVSIM \textit{navtest}~\cite{dauner2024navsim}:
\begin{itemize}
\item \textbf{Collision despite the forecast:}
In roughly one-third of Qwen-Drive's collision cases, the planned trajectory intersects the constant-velocity extrapolation of a detected vehicle, based on the VLA's velocity estimate (\cref{fig:gap}). Separately, DriveVLA-W0's world-model attention is concentrated on the hazard: its most-attended \textit{world model} tokens overlap the hazard 3--5$\times$ as frequently as an equally sized random sample (\cref{sec:gap}).
  \item \textbf{Baseline hazard attention analysis:} Contrary to expectations, the \textit{action expert} in both Qwen-Drive and DriveVLA-W0 does not exhibit increased attention to hazard objects with which they collide, compared to non-hazardous lead vehicles, as shown in \cref{fig:gapbars}.
  \item \textbf{Increased attention improves outcomes:} Increasing the action expert’s attention to hazard image tokens prevents a quarter to a third of collisions.

\end{itemize}

These observations suggest a knowing–doing gap: in many collision cases, the models encode information about the hazard but fail to translate it into a safe action.

We address this gap with \method{} (\textbf{R}eweighted \textbf{A}ttention \textbf{W}ith self-\textbf{D}istillation, \cref{fig:method}), which is a self-distillation method that does not require ground truth labels. A \textbf{teacher network} increases the action expert’s attention to image tokens identified as hazards using the model’s explicit spatiotemporal knowledge of the scene. For Qwen-Drive, these hazard tokens are extracted from the perception head, while for DriveVLA-W0, they are identified by the world model (\cref{sec:method}). The resulting attention behavior is distilled into a \textbf{student action expert} using Low-Rank Adaptation (LoRA) ~\cite{hu2022lora}. At inference, the student requires no perception module, world-model pass, or explicit attention modification, adding no latency. These components are used only for self-supervision during training and require no ground-truth labels. Because the model itself serves as the teacher, the method can be viewed as context distillation~\cite{snell2022context}.

\noindent\textbf{Contributions:}
\begin{enumerate}
\item We provide a benchmark-scale analysis of the knowing--doing gap in two recent driving VLAs with different forms of explicit scene knowledge. Unlike prior work on the language--action gap, we focus on the VLAs' explicit spatiotemporal knowledge of the scene.

\item We introduce \method{}, a self-distillation framework that trains the model to attend more to hazard objects. It derives supervision from the model’s spatiotemporal knowledge, helping bridge the knowing–doing gap. The distilled model adds no inference cost.
\item We show that standard fine-tuning and ground-truth perception supervision are less effective than supervision derived from the model's explicit knowledge. These results support the presence of a knowing--doing gap: the model has access to relevant information but does not attend to it sufficiently when generating actions.
\item We demonstrate consistent gains across three benchmarks: open-loop evaluation on NAVSIM, zero-shot transfer to a new vehicle with nuReasoning, and closed-loop evaluation using AlpaSim (\cref{fig:gap}).
\end{enumerate}
\section{Related work}
\label{sec:related}

\noindent\textbf{Driving VLAs.} VLAs are gaining increasing attention as a promising paradigm for autonomous driving, owing to their ability to unify visual perception, semantic reasoning, and action generation ~\cite{zhou2025autovla, li2025recogdrive, drivema2026, refinedrive2026, qwendrive2026, li2025drivevlaw0}. Recent VLAs add a perception head~\cite{qwendrive2026} or a world model that predicts future frames~\cite{li2025drivevlaw0} as auxiliary supervision. \method{} is a plug-in that uses such auxiliary knowledge to reduce collisions.

\noindent\textbf{Knowing--doing and consistency gaps.} A similar knowing--doing gap describes LLM agents whose language rationales are correct but whose actions are greedy~\cite{schmied2026greedy}. In robot navigation, probing shows that
VLAs encode collision-relevant signals that behavior cloning fails to act on~\cite{wang2026salsa}. In driving, the consistency between a VLA's \emph{language} reasoning and its trajectory has been measured and optimized~\cite{alpamayo2025,vlafaithful2026,drivema2026, renz2025simlingo}. Our gap is between the explicit \textit{spatiotemporal} knowledge of the model and its action, and we reduce it without ground-truth labels.

\noindent\textbf{Attention steering.} Inference-time attention steering has been used for LLMs~\cite{zhang2024pasta} and against hallucination in VLMs~\cite{paint2025,adavboost2026}. Concurrently, a bounded bias is applied to the visual tokens of detector-localized actors, producing graded changes in the resulting trajectories~\cite{prasad2026steering}. These methods steer at inference with an external localizer. \method{} uses steering only as a
training-time teacher, with the model's own spatiotemporal knowledge as the localizer, avoiding any additional inference latency.

\noindent\textbf{Attention supervision and distillation.} Previous work has used semantic maps to supervise a driving model’s attention ~\cite{porres2024guiding}. Privileged-teacher distillation~\cite{chen2019lbc,zhang2021roach} uses
ground-truth states, while attention transfer~\cite{zagoruyko2017attention} and knowledge distillation~\cite{hinton2015distilling} transfer a stronger model's knowledge. Our teacher has no external privileged input: it is the same model, steered by its spatiotemporal knowledge.

\section{The knowing--doing gap}
\label{sec:gap}

\begin{figure}[t]
  \centering
  \includegraphics[width=\linewidth]{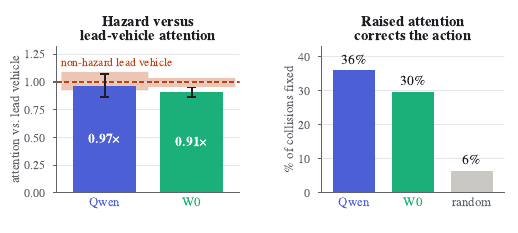}
\caption{\textbf{Attention analysis on navtest collisions.}
\emph{Left}: The \textit{action expert} in both VLAs does not exhibit increased attention toward hazard objects compared to non-hazardous lead vehicles. \emph{Right}: fraction of collisions resolved by increasing the action expert's attention logits on the hazard tokens. Ground-truth hazard tokens are used only for this diagnostic. \method{} extracts hazard tokens from the model's perception head or world model.}
\label{fig:gapbars}
\end{figure}

Before introducing our method, we quantitatively characterize the knowing–doing gap by assessing whether VLA models’ spatiotemporal representations encode hazards in at-fault collisions. We conduct this analysis on NAVSIM's \textit{navtest} benchmark under open-loop evaluation at the official 4\,s horizon. Qwen-Drive-1.0-4B~\cite{qwendrive2026} processes three front-camera views over four timesteps and represents the scene through a perception head predicting 3D boxes, their velocities, and a drivable-area map. DriveVLA-W0~\cite{li2025drivevlaw0} processes one front-camera view over two timesteps and represents scene dynamics through an autoregressive world model predicting the next frame's visual tokens (1\,s future). Both generate trajectories with flow-matching action experts that attend to the VLM's key--value cache.

\noindent\textbf{Collisions despite the spatiotemporal knowledge.} For each \textit{navtest} at-fault collision, we assess whether the model's spatiotemporal knowledge contains information about the hazard at $t_0$.
Since Qwen-Drive's perception head outputs 3D bounding boxes and estimates each object’s velocity, we perform constant-velocity extrapolation of detected agents. In 32\% of the collision cases, the extrapolated bounding box intersects the planned trajectory. This illustrates the knowing--doing gap: the model plans a trajectory that leads to an easily predictable collision based on its own spatiotemporal knowledge. For DriveVLA-W0, the spatiotemporal knowledge is represented in the world model. For each image token of the predicted frame, we analyze its attention over the current-frame tokens, conditioned on the model's own trajectory, and average over tokens, heads and layers. Across \mbox{$k\in(0.2\%, 10\%)$}, the \(k\) most-attended tokens overlap the hazard 3–5 times as often as an equally sized random sample of image tokens (sensitivity sweep in \cref{sec:supp:topk}). This suggests that, although the world model encodes information about the hazard object, the action expert does not adequately account for it: its predicted trajectory still collides with the hazard.

\noindent\textbf{Increased hazard attention corrects the action.} \textit{Manually} increasing the action expert’s attention logits for \textit{ground-truth} hazard tokens produces graded changes to the plan, resolving 36\% of Qwen-Drive’s collisions and 29.7\% of DriveVLA-W0’s (\cref{fig:gapbars}). However, such attention modifications are not feasible at run time because ground-truth labels are unavailable. Instead, we seek to \textit{teach} this behavior without external inference-time checks, additional model parameters, or increased inference latency. We therefore introduce \method{}, which teaches the action expert to prioritize hazard tokens identified from its own spatiotemporal knowledge.

\section{Method}
\label{sec:method}

\begin{figure*}[t]
  \centering
  \includegraphics[width=\textwidth]{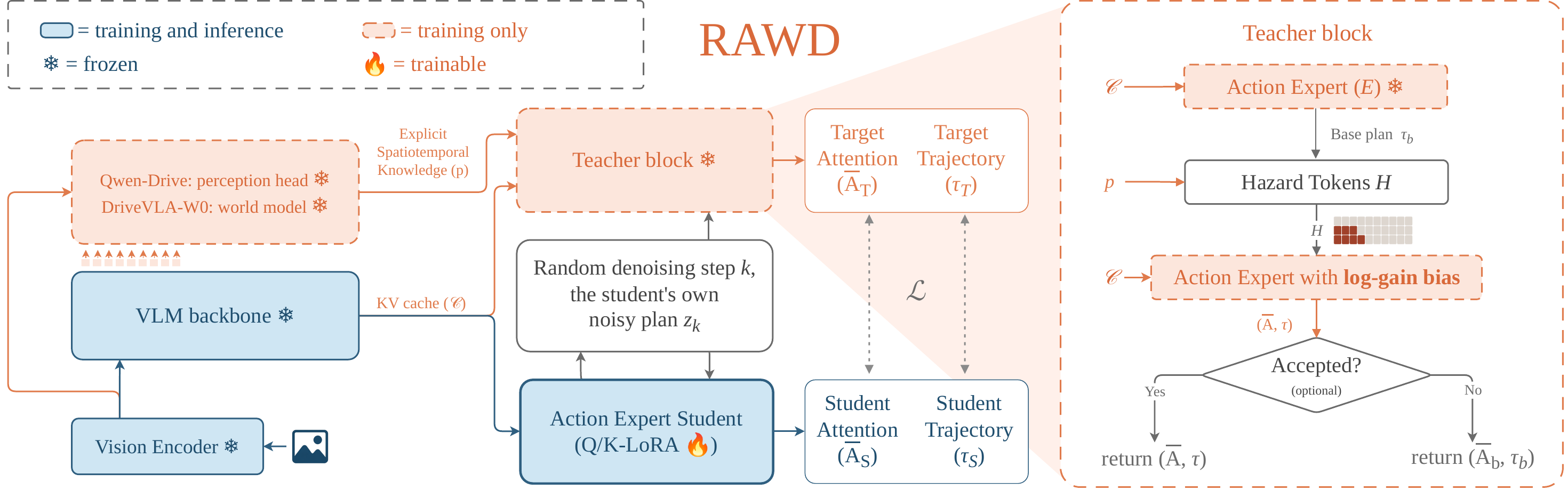}
  \caption{\textbf{\method{}.} During training, the frozen action expert \(E\) plans a base trajectory \(\tau_b\) at a random denoising step \(k\) from the student's noisy state \(z_k\). The model's spatiotemporal signal \(p\) (perception head or world model) selects hazard tokens \(H\). The same frozen expert increases attention to \(H\), producing the teacher's attention and trajectory. An optional, model-specific self-check determines whether to accept the teacher’s target. Otherwise, the base plan and attention serve as targets. At inference, only the VLM backbone and student run.}
  \label{fig:method}
\end{figure*}

\noindent \method{} is a self-distillation framework for VLAs that predict explicit spatiotemporal scene representations and use transformer-based action experts. A teacher network raises attention on hazard tokens identified by the model's explicit scene understanding. The student action expert learns this behavior without needing access to the scene representation, avoiding any additional latency during deployment.

\noindent\textbf{Hazard token extraction.} For both Qwen-Drive and DriveVLA-W0, we follow the same principle: we identify hazard tokens using the spatiotemporal information available to each model.
\begin{itemize}
    \item Qwen-Drive's perception head predicts 3D boxes with velocities and a drivable-area map. We check the base plan against this perception: a frame is classified as a \textit{conflict} if the planned trajectory overlaps a detected bounding box at any future timestep. The box position is extrapolated using the object's estimated velocity under a constant-velocity assumption. The hazard tokens \(H\) are the image tokens covered by detections within the driving corridor at \(t_0\), obtained by projecting the bounding-box corners into the current-frame camera views. More details are presented in \cref{app:teacher}.
    \item DriveVLA-W0 lacks explicit object detections but includes a world model that predicts the next frame. As discussed in \cref{sec:gap}, its \(k\) most-attended world-model tokens overlap the collision object 3–5 times more often than an equally sized random sample. We define the hazard-token set \(H\) as the top \(2\%\) of world-model tokens by attention at \(t_0\). A sensitivity analysis shows that our findings are robust to the choice of threshold (\cref{sec:supp:topk}).
\end{itemize}

\noindent\textbf{Teacher.} The teacher is identical to the frozen action expert, except that it assigns greater attention to hazard tokens. This is achieved through \textbf{log-gain bias}. In layer $\ell$, head $h$ and query $q$, the action expert attends to the VLM-cache with
\begin{equation}
  A^{\ell,h}_{q} = \operatorname{softmax}\!\Big(\tfrac{Q^{\ell,h}_q K^{\ell,h\top}}{\sqrt{d}} +
  \boldsymbol{\beta}\Big),
  \label{eq:attn}
\end{equation}

where $Q^{\ell,h}_q \in \mathbb{R}^{1\times d}$ is the query of the action token $q$, $K^{\ell,h} \in \mathbb{R}^{N\times d}$ stacks the keys of the cached tokens $N$, and $d$ is the head dimension. The bias $\boldsymbol{\beta} \in \mathbb{R}^{N}$ is the only change to the standard attention: it has one entry per cached token, shared across layers, heads and queries. We set its entries to $\beta_j=\log g$ for every hazard token $j\in H$ and $\beta_j=0$ otherwise, which multiplies each hazard token's \textit{unnormalized} attention weight by $g$.
We define $g$ as the gain at which the hazard tokens receive as much attention as the rest of the image tokens together, measured offline on NAVSIM's \textit{navtrain} split ($g=211$ for Qwen-Drive and $g=38$ for DriveVLA-W0). Therefore, $g$ is not tuned but measured, with the same rule for both VLAs. This yields the modified attention \(\bar A\) and the resulting action-expert trajectory \(\tau\). Here, \(\bar A = [\bar A^1,\ldots,\bar A^L]\) is the attention averaged over heads and queries at each of the \(L\) layers:
\begin{equation}
  \bar A^{\ell} = \frac{1}{n_h\, n_q}\sum_{h=1}^{n_h}\sum_{q=1}^{n_q} A^{\ell,h}_{q},
  \qquad \ell = 1,\dots,L.
  \label{eq:abar}
\end{equation}

Qwen-Drive’s perception enables an additional self-check: we accept the modified teacher target \((\bar A, \tau)\) only if it improves upon the base plan \((\bar A_b, \tau_b)\) according to an energy function derived from Qwen-Drive’s perception (see \cref{app:teacher}). This check is unavailable for DriveVLA-W0, which does not provide explicit bounding boxes.

\noindent\textbf{Student.} The student adds rank-16 LoRA adapters into the query and key projections of all expert layers. The VLM, the perception head or world model, and all other weights stay frozen. The loss is defined as
\begin{equation}
\label{eq:loss}
  \mathcal{L} = w\Big[\lambda_{\mathrm{att}} \sum_{\ell} \operatorname{KL}\big(\bar A^{\ell}_{T}\,\|\,\bar
  A^{\ell}_S\big) + \lambda_{\tau}\,\rho(\tau_S, \tau_T)\Big],
\end{equation}

\noindent where $\bar A^{\ell}_S$ is the student's attention in layer $\ell$, averaged over heads and queries.
 $\tau_S$ is its
predicted trajectory, and $\rho$ is the Smooth-L1 (Huber) loss over the trajectory's waypoints. $\bar A^{\ell}_T$ and $\tau_T$ are the targets: the teacher's modified output $(\bar A^{\ell}, \tau)$ on accepted frames, or the frozen expert's base plan $(\bar A^{\ell}_b, \tau_b)$ otherwise. The hyperparameter $w$ weights accepted teacher frames, prioritizing samples where the teacher improves upon the baseline. The coefficients $\lambda_{\mathrm{att}}$ and $\lambda_\tau$ weight the attention and trajectory losses. We use attention matching for Qwen-Drive and trajectory matching for DriveVLA-W0, and the choice is supported by the ablation in \cref{app:loss}. Because only the query and key projections are modified, the student retains the original model’s inference procedure, requiring no perception head, world-model passes, or attention biases.
\section{Experiments}
\label{sec:exp}

\begin{table*}[t]
  \caption{\textbf{The main results} (\textit{navtest}, 12{,}146 scenes). The different baselines are presented in \cref{sec:exp}. \emph{Solved}: base failures that the model solves; \emph{new}: passing scenes it breaks, both as a share of the base failures. The models are trained over 3 seeds, where every seed is significant ($p\leq2\cdot10^{-8}$, McNemar). We report results for one seed of the braking controllers (\(^\dagger\)), which are rule-based and require no training. The full sweep over $D$ and $d$ is in \cref{sec:supp:braking}. In this table, we report the braking controllers with the fewest collisions on \textit{navtest}. }
  \centering
  \small                          %
  \resizebox{\textwidth}{!}{     %
  \begin{tabular}{@{}ll rrrr rr r@{}}
    \toprule
    & & \multicolumn{3}{c}{Collisions}  & \multicolumn{2}{c}{TTC violations} & \\
    \cmidrule(lr){2-5}\cmidrule(lr){6-7}
    Model & count ($\downarrow$) & net ($\downarrow$) & solved ($\uparrow$) & new ($\downarrow$) & count ($\downarrow$) & net ($\downarrow$)  & $\Delta$\pdms{} ($\uparrow$) \\
    \midrule
    \addlinespace[2pt]
    Qwen-Drive (base) & 196 & -- & -- & -- & 546 & -- &  -- \\
    \quad   Plain fine-tuning & $209\pm18$ & $+6\pm9\%$ & $11\pm5\%$ & $17\pm5\%$ & $580\pm31$ & $+6\pm6\%$ & $-1.53\pm0.29$ \\
    \quad \method{} with ground-truth hazard tokens & $153\pm8$ & $-22\pm4\%$ & $26\pm4\%$ & $\mathbf{4}\pm0\%$ & $455\pm27$ & $-17\pm5\%$ & $+0.33\pm0.04$ \\

    \quad \method{} with random token control & $178\pm4$ & $-9\pm2\%$ & $13\pm1\%$ & $\mathbf{4}\pm1\%$ & $509\pm4$ & $-7\pm1\%$ & $+0.18\pm0.02$ \\

    \quad \method{} without self-check & $184\pm23$ & $-6\pm12\%$ & $\mathbf{72\pm2\%}$ & $66\pm13\%$ & $414\pm46$ & $-24\pm8\%$ & $-2.69\pm0.79$ \\

    \quad Braking controller A \textsuperscript{\dag} (D=3\,m/s$^2$) & 157 & $-20\%$ & 34\% & 14\% & 493 & $-10\%$ & $-$0.78 \\
    \quad Braking controller B \textsuperscript{\dag} (d=8\,m) & 172 & $-12\%$ & 33\% & 21\% & 495 & $-9\%$ & $-$0.75 \\
    \quad \textbf{RAWD} (ours) & $\mathbf{139}\pm6$ & $\mathbf{-29}\pm3\%$ & $36\pm2\%$ & $7\pm1\%$
  & $\mathbf{411}\pm2$ & $\mathbf{-25}\pm0\%$ & $\mathbf{+0.43}\pm0.04$ \\
    \addlinespace[2pt]
    \hline
    \addlinespace[4pt]
    Qwen-Drive (base, 5s horizon) & 481 & -- & -- & -- & 1036 & -- &  -- \\
      \quad \method{} with ground-truth hazard tokens (5s horizon) & $409\pm7$ & $-15\pm1\%$ & $22\pm2\%$ & $7\pm1\%$ & $900\pm34$ & $-13\pm3\%$ & $+0.64\pm0.08$ \\
    \quad \method{} with random token control (5\,s horizon) & $452\pm5$ & $-6\pm1\%$ & $9\pm1\%$ & $\mathbf{3\pm0\%}$ & $1000\pm6$ & $-3\pm1\%$ & $+0.29\pm0.05$ \\
    \quad \textbf{RAWD} (ours, 5s horizon) & $\mathbf{380}\pm11$ & $\mathbf{-21}\pm2\%$ & $\mathbf{29}\pm2\%$ & $9\pm0\%$ & $\mathbf{841}\pm17$ & $\mathbf{-19}\pm2\%$ & $\mathbf{+1.01}\pm0.06$ \\
    \addlinespace[2pt]
    \hline
    \addlinespace[4pt]
    DriveVLA-W0 (base) & 225 & -- & -- & -- & 608 & -- & -- \\
    \quad Plain fine-tuning & $228\pm6$ & $+1\pm2\%$ & $9\pm1\%$ & $10\pm2\%$ & $640\pm14$ & $+5\pm2\%$ & $+0.28\pm0.23$ \\
    \quad \method{} with random token control & $209\pm3$ & $-7\pm1\%$ & $11\pm1\%$ & $\mathbf{4}\pm1\%$ & $612\pm5$ & $+1\pm1\%$ & $\mathbf{+0.40}\pm0.10$ \\
    \quad \textbf{RAWD} (ours) & $\mathbf{164}\pm2$ & $\mathbf{-27}\pm1\%$ & $\mathbf{31}\pm1\%$ & $\mathbf{4}\pm1\%$ & $\mathbf{495}\pm7$ & $\mathbf{-19}\pm1\%$ & $+0.38\pm0.17$ \\
    \bottomrule
  \end{tabular}}
  \label{tab:own}
\end{table*}
\noindent\textbf{Benchmarks.} (1) We perform open-loop evaluation on \emph{NAVSIM navtest}~\cite{dauner2024navsim} (12{,}146 scenes), at the official 4\,s horizon. For Qwen-Drive's native 5\,s plans, we also perform extended NAVSIM evaluations at 5\,s. (2) Zero-shot evaluation is performed on \emph{nuReasoning}~\cite{nureasoning}, using a new vehicle and camera rig. The evaluation dataset consists of 1{,}000 clips from 506 long-tail drive logs (12{,}358 annotated frames) scored with the official devkit and with NAVSIM's PDM scorer.
(3) We also conduct closed-loop evaluation in \emph{AlpaSim}~\cite{alpasim} on held-out NuRec \textit{PAI-AV} scenes~\cite{nurec}, using 20-second rollouts with non-reactive traffic. We obtain at-fault collision metrics from AlpaSim and also compute time to collision according to NAVSIM’s rule.

\noindent\textbf{Baselines.} We compare \method{} against five baselines. (1) \textit{Base model}: Qwen-Drive and DriveVLA-W0 evaluated zero-shot, without additional training. (2) \textit{Plain fine-tuning}: the base models fine-tuned with trajectory imitation on the same data and for the same number of training steps as \method{}. (3) \textit{Random-token control}: a variant of \method{} in which hazard tokens are selected randomly from the vision tokens. This baseline tests whether explicit model knowledge improves hazard token selection. (4) \textit{Ground-truth hazard tokens} (Qwen-Drive only): A variant of \method{} in which hazard tokens are extracted from ground-truth 3D boxes rather than the perception head’s predictions. The self-check trigger continues to use the model’s own perception. Thus, the teacher differs only in the hazard token extraction mechanism.
(5)\textit{ Rule-based braking controller}: When the self-check flags the base plan, a rule-based controller preserves its path and decelerates along it, either at a fixed rate \(D\) (controller A) or at a rate sufficient to stop \(d\) meters before the predicted conflict (controller B). We sweep over \(D\) and \(d\) (\cref{sec:supp:braking}) and compare \method{} with the braking controllers that achieve the fewest net collisions.

\noindent\textbf{Metrics.} Because \method{} targets failures on near-saturated benchmarks, we report aggregate scores alongside failure counts for collisions and time-to-collision (TTC) violations. For each failure type, let \(B\) be the number of failures in the baseline. We define \textit{solved} as the fraction of these failures that pass after applying \method{}, and \textit{new} as the number of previously passing scenes that fail after applying \method{}, divided by \(B\). The net change is \textit{solved} minus \textit{new}. We report paired 95\% bootstrap confidence intervals and use McNemar’s test for failure counts.

\noindent\textbf{Training.} Every student is trained for 2{,}000 steps on \textit{navtrain} with AdamW at a learning rate of $2\times10^{-4}$ (3 seeds). The protocol is fixed in advance, and we always report the final checkpoint. For closed-loop evaluation, we train on half \textit{navtrain}, half AlpaSim recordings of \textit{PAI-AV} scenes disjoint from the evaluation (\textit{NAVSIM + PAI}). For Qwen-Drive, the perception head used by the teacher is separately adapted to the \textit{PAI-AV} recordings, but the distillation itself uses no labels.

\subsection{Open-loop evaluation: NAVSIM}
\label{sec:exp:navtest}

\begin{table}[t]
  \caption{\textbf{navtest sub-scores} ($\times100$, higher is better). Shading: \colorbox{rank1}{\textcolor{white}{\textbf{best}}}, \colorbox{rank2}{second}, \colorbox{rank3}{third} per column. \method{} shows greatest improvement in the collision terms (NC, TTC).}
  \centering
  \small
  \setlength{\tabcolsep}{2.5pt}
  \resizebox{\linewidth}{!}{\begin{tabular}{@{}lcccccc@{}}
    \toprule
    Method & Type & NC & DAC & TTC & EP & \pdms{} \\
    \midrule
    TransFuser~\cite{chitta2023transfuser} & E2E & 97.7 & 92.8 & 92.8 & 79.2 & 84.0 \\
    DiffusionDrive~\cite{liao2025diffusiondrive} & E2E & 98.2 & 96.2 & 94.7 & 82.2 & 88.1 \\
    AutoVLA~\cite{zhou2025autovla} & VLA & 98.4 & 95.6 & \first{98.0} & 81.9 & 89.1 \\
    ReCogDrive~\cite{li2025recogdrive} & VLA & 97.9 & 97.3 & 94.9 & \first{87.3} & \third{90.8} \\
    DriveMA~\cite{drivema2026} & VLA & \second{98.7} & 97.8 & 95.5 & \third{86.7} & \second{91.2} \\
    RefineDrive~\cite{refinedrive2026} (contemporous) & VLA & \second{98.7} & \second{98.2} & \third{95.9} & \second{87.2} & \first{91.7}
    \\
    Qwen-Drive-RL (reported) & VLA & \third{98.6} & \second{98.2} & \third{95.9} & 84.8 & 90.7 \\
    DriveVLA-W0 (reported, flow matching) & VLA & 98.4 & 95.3 & 95.2 & 80.9 & 87.2 \\
    \midrule
    Qwen-Drive-RL (our eval) & VLA & 98.4 & \third{98.1} & 95.5 & 84.3 & 90.2 \\
    \quad + \method{} (3 seeds) & VLA & \first{98.9} & \first{98.3} & \second{96.6} & 83.8 & 90.7 \\
    \midrule

    DriveVLA-W0 (our eval, flow matching) & VLA & 98.2 & 94.7 & 95.0 & 80.4 & 86.5 \\
    \quad + \method{} (3 seeds) & VLA & \second{98.7} & 95.0 & \third{95.9} & 79.8 & 86.9 \\
    \bottomrule
  \end{tabular}}
  \label{tab:subscores}
\end{table}

\begin{figure}[t]
  \centering
  \includegraphics[width=\linewidth]{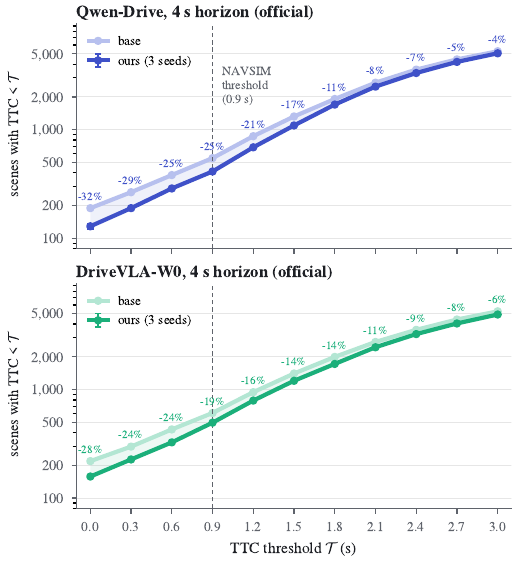}
  \caption{\textbf{TTC at different thresholds  $\mathcal{T}$ (\textit{navtest}).} The plot shows the number of scenes with TTC violations (on a log scale) at threshold $\mathcal{T}$ and the relative change. The reduction is greatest for imminent conflicts and diminishes toward 3\,s, where most violations arise from ordinary car-following.}
  \label{fig:ttc}
\end{figure}

\cref{tab:own} gives the main open-loop result. For both VLAs, \method{} removes about a quarter to a third of the collisions ($29\pm3\%$ for Qwen-Drive and $27\pm1\%$ for DriveVLA-W0, over three seeds each) solving 31--36\% of the base's collisions while introducing 4--7\%. TTC violations drop by 25\% and 19\%. The effect holds at Qwen-Drive's native 5\,s horizon ($-21\%$ collisions, $-19\%$ TTC), where more of its failures lie. In \pdms{} the gain is $+0.43$ and $+0.38$ (\cref{tab:subscores}), concentrated in the collision terms, with ego progress slightly lower ($-0.5$ to $-0.6$). The results agree closely across seeds (at most $\pm0.17$ \pdms{} and $\pm6$ collisions). The gains do not depend on static objects: \method{} solves 33\% of Qwen-Drive's collisions with objects moving at $\geq3$\,m/s at $t_0$ (DriveVLA-W0: 28\%), against 38\% (DriveVLA-W0: 30\%) with static ones (\cref{sec:sup:speed}), showing that the increased attention helps for both static and moving hazards. Among the collisions in which the base plan intersects the model's own forecast, \method{} solves 39\%, showing that the gains hold where the knowing--doing gap is most explicit.

\begin{figure*}[t]
  \centering
  \includegraphics[width=\textwidth]{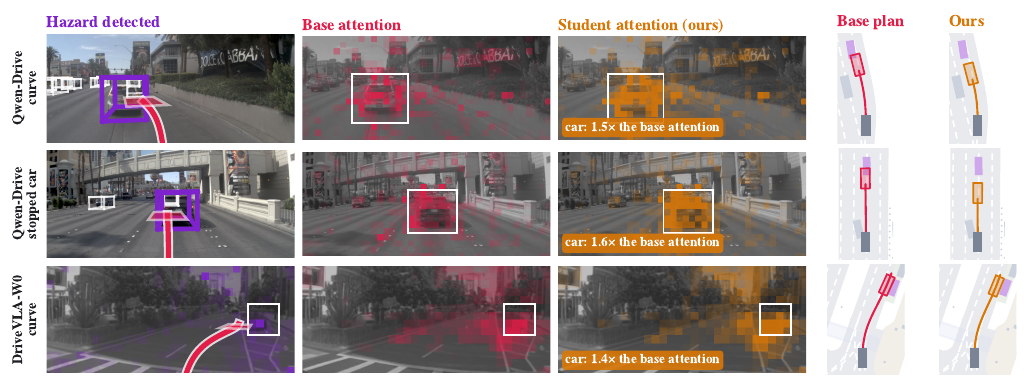}
    \caption{\textbf{Collision-avoidance examples} (\textit{navtest}). Three base-plan collisions avoided by \method{}. Rows show Qwen-Drive in a curve, Qwen-Drive behind a stopped car, and DriveVLA-W0 in a curve. After distillation, the student's attention on hazard tokens increases, without inference-time attention edits. Bird's-eye views show trajectories at maximum overlap.
}
  \label{fig:qualitative}
\end{figure*}

\cref{fig:ttc} reports results across different TTC thresholds on NAVSIM. The reduction is greatest for imminent conflicts ($-32\pm3\%$ and $-28\pm1\%$ at contact) and diminishes as TTC approaches 3\,s. This pattern suggests that \method{} primarily addresses hazards the model is close to violating, rather than reducing speed generally. \cref{fig:qualitative} presents qualitative examples of avoided collisions.

\noindent\textbf{Ego progress.} The trained student brakes selectively with Qwen-Drive as backbone. In scenes where the base plan is collision-free, the median planned distance at 4\,s is reduced by only $0.07$\,m, whereas in scenes where the base plan collides, it is reduced by a median of 0.5\,m. DriveVLA-W0's student exhibits more uniform caution, reducing planned distance by approximately 0.5\,m in both groups. Despite these differences, ego progress in scenes where the base plan is collision-free decreases by only 1.2\% for Qwen-Drive and 1.4\% for DriveVLA-W0. This suggests that both students largely preserve progress when the base plan is already collision-free.

\begin{figure}[t]
  \centering
  \includegraphics[width=\linewidth]{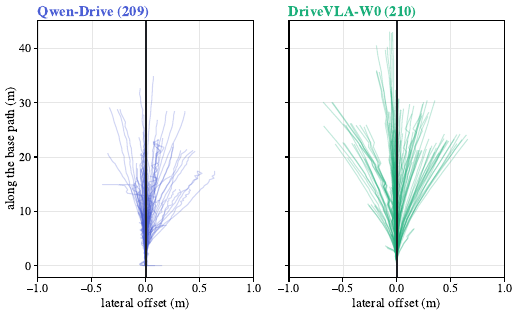}
  \caption{\textbf{Collision-avoidance maneuvers.} Student plans for every avoided \textit{navtest} collision (3 seeds pooled), projected into the base plan’s frame, with the base path aligned to the vertical axis}
  \label{fig:control_paths}
\end{figure}

\noindent\textbf{Rule-based braking.} A rule that brakes when the model's constant-velocity forecasts predict a collision with the planned path resolves almost as many collisions as \method{} (33--34\% vs.\ 36\%). However, it also brakes in safe scenes and introduces 14--21\% new collisions. This limits the total reduction to at most 20\% (at 3\,m/s$^2$, the best deceleration on navtest) and lowers PDMS by 0.5--1.1 for every deceleration from 1 to 8\,m/s$^2$ (\cref{tab:own}, \cref{tab:supp:braking}). Braking harder solves no more collisions: it only adds new ones and, above 4\,m/s$^2$, violates the comfort bound. Additionally, the rule reduces ego progress by 1.5--2.6 points (vs.\ 0.5 for \method{}). \cref{fig:control_paths} shows all collision-avoidance paths and illustrates that \method{} also avoids collisions through lateral shifts, not only braking.

\begin{table}[t]
  \caption{\textbf{navhard two-stage evaluation} using the official NAVSIM v2.2 scorer on 450 + 5{,}462 scenes.}
  \centering
  \small
  \setlength{\tabcolsep}{4pt}
  \begin{tabular}{@{}lccc@{}}
    \toprule
    Qwen-Drive & Stage 1 & Stage 2 & EPDMS \\
    \midrule
    Base (our eval.) & 75.6 & 40.1 & 30.4 \\
    \method{} (3 seeds) & \textbf{\pmstd{76.7}{0.7}} & \textbf{\pmstd{42.0}{0.3}} & \textbf{\pmstd{32.2}{0.5}} \\
    Random-token control & 75.7 & 40.5 & 30.5 \\
    \bottomrule
  \end{tabular}
  \label{tab:navhard}
\end{table}

\noindent\textbf{navhard.} On NAVSIM's more challenging two-stage benchmark, \method{} improves Qwen-Drive's EPDMS by \(1.8\pm0.5\) across three seeds, while the random-token control shows little change (\(+0.1\); \cref{tab:navhard}). The base model's score remains well below those of \textit{navhard}-specialized methods (EPDMS 41--51), consistent with the baseline models not being state of the art on this benchmark.

\noindent\textbf{Statistical power.} NAVSIM's \textit{navtest} split is near-saturated, leaving only hundreds of baseline failures. Because both models are evaluated on the same scenes, we use exact paired McNemar tests, which assess only scenes where their outcomes differ. For both VLAs, every seed shows a statistically significant reduction in failures (\(p\leq2\cdot10^{-8}\)). The reduction is also observed across larger failure pools: at the $5\,s$ horizon (481 collisions and 1{,}036 TTC violations), throughout the TTC sweep (up to 5{,}263 near-conflicts, with significant results at every threshold, \cref{fig:ttc}), and across 12{,}358 nuReasoning frames (\cref{sec:exp:nureasoning}). Controls evaluated on the same scenes show no comparable effect.

\subsection{Own knowledge versus external supervision}
\label{sec:exp:own}

\method{} trains the action expert to attend to information already existing in the model. \cref{tab:own} tests whether the model's \emph{own} explicit knowledge matters. Raising the attention on random tokens with the same gain solves 7--9\% of the collisions in both
VLAs, against 27\%--29\% for the model's own hazard tokens trained on the same data (DriveVLA-W0: collisions $p=3\cdot10^{-8}$, TTC $p=7\cdot10^{-16}$; Qwen-Drive: $p=3\cdot10^{-5}$ and $7\cdot10^{-9}$). More surprisingly, replacing the model's own hazard tokens with tokens extracted from ground-truth bounding boxes using the same pipeline leaves more collisions ($-22\%$ vs.\ $-29\%$ for \method{} , 3 seeds each). Compared scene by scene, the difference is significant for collisions and TTC violations (\cref{app:gt}). \method{} fixes more of the base model's collisions, while ground-truth tokens break fewer passing scenes.

\noindent\textbf{Comparison with plain fine-tuning.} Plain fine-tuning of the same LoRA on the same data and steps, with the logged human trajectory as target, does not reduce collisions for either VLA (\cref{tab:own}). It shifts Qwen-Drive’s RL-tuned planner toward imitation-based behavior and degrades performance across all failure categories ($-1.5$ \pdms{}). On DriveVLA-W0, it improves \pdms{} by $+0.28$, driven by off-road and progress, but leaves collisions and TTC unchanged. Against it, \method{} has 27--41\% fewer collisions ($p\leq2\cdot10^{-12}$).

\subsection{Zero-shot transfer: nuReasoning}
\label{sec:exp:nureasoning}

\begin{table*}[t]
\caption{\textbf{Beyond navtest.} \textbf{(a)} Zero-shot nuReasoning validation \textbf{(b)} Held-out AlpaSim PAI-AV scenes in closed loop (20\,s, 3 rollouts per scene, students trained on a mix of NAVSIM and PAI). In the \textit{control} evaluations, hazard tokens are selected at random from the image tokens. Bold indicates significance (95\% bootstrap).}
  \centering
  \small
  \setlength{\tabcolsep}{4pt}
   \textbf{(a) Zero-shot on nuReasoning} (open loop, NAVSIM-trained students, 3 seeds)\\[2pt]
   \begin{tabular}{@{}l r@{\,$\to$\,}l r c r@{\,$\to$\,}l r c@{}}
    \toprule
    & \multicolumn{4}{c}{Qwen-Drive} & \multicolumn{4}{c}{DriveVLA-W0} \\
    \cmidrule(lr){2-5}\cmidrule(l){6-9}
    Failure ($\downarrow$) & \multicolumn{2}{c}{base\,$\to$\,ours} & net & $\Delta$, pp & \multicolumn{2}{c}{base\,$\to$\,ours} & net & $\Delta$, pp \\
    \midrule
    Agent collision (official) & 5.24\% & 4.57\% & $\mathbf{-13\%}$ & $-$\pmstd{0.66}{0.05} & 9.49\% & 8.76\% & $\mathbf{-8\%}$ & $-$\pmstd{0.73}{0.10} \\
    TTC violation (PDM, 4\,s) & 7.24\% & 6.85\% & $\mathbf{-5\%}$ & $-$\pmstd{0.39}{0.11} & 11.36\% & 10.73\% & $\mathbf{-6\%}$ & $-$\pmstd{0.62}{0.22} \\
    Collision (PDM, 4\,s) & 7.48\% & 7.14\% & $-4\%$ & $-$\pmstd{0.34}{0.10} & 11.51\% & 10.71\% & $\mathbf{-7\%}$ & $-$\pmstd{0.80}{0.27} \\
    \bottomrule
  \end{tabular}

    \vspace{6pt}
    \textbf{(b) Closed loop on held-out AlpaSim PAI-AV scenes} (20\,s, NAVSIM + PAI students)\\[2pt]
    \begin{tabular}{@{}l rrr rr rrr rr@{}}
    \toprule
    & \multicolumn{5}{c}{Qwen-Drive} & \multicolumn{5}{c}{DriveVLA-W0} \\
    \cmidrule(lr){2-6}\cmidrule(l){7-11}
    Metric ($\downarrow$) & Base & Ours & Control & Ours $-$ base & Ours $-$ ctrl. & Base & Ours & Control & Ours $-$ base & Ours $-$ ctrl. \\
    \midrule
    TTC, agent ahead & 26.7\% & \textbf{24.8\%} & 25.6\% & $\mathbf{-2.0}$ & $-$0.9 & 33.0\% & \textbf{29.7\%} & 33.8\% & $\mathbf{-3.4}$ & $\mathbf{-4.2}$ \\
    TTC, not behind & 41.0\% & \textbf{38.5\%} & 40.1\% & $\mathbf{-2.5}$ & $\mathbf{-1.7}$ & 46.1\% & 45.1\% & 47.4\% & $-$1.0 & $\mathbf{-2.4}$ \\
    Min TTC $<1$\,s & 45.2\% & \textbf{43.7\%} & 45.2\% & $\mathbf{-1.4}$ & $\mathbf{-1.5}$ & 47.0\% & 47.2\% & 47.8\% & $+$0.3 & $-$0.6 \\
    At-fault collision & 6.5\% & 6.2\% & 6.0\% & $-$0.3 & $+$0.2 & 6.1\% & \textbf{5.2\%} & 6.7\% & $\mathbf{-1.0}$ & $\mathbf{-1.5}$ \\

    \bottomrule
  \end{tabular}

  \label{tab:nureasoning}
\end{table*}

nuReasoning evaluates transfer to unseen conditions without additional training, including a new vehicle, a camera rig with a narrower field of view, and previously unseen cities.
The safety gains transfer for both VLAs  (\cref{tab:nureasoning}): agent collisions drop by $13\pm1\%$ (Qwen-Drive) and $8\pm1\%$ (DriveVLA-W0, 3 seeds each) under the official devkit, and TTC violations by 5--6\%. The gains are smaller than on \textit{navtest}, as expected under the distribution shift.

\subsection{Closed-loop evaluation: AlpaSim PAI-AV}
\label{sec:exp:closed}

In closed-loop evaluation, the model's errors compound over 20\,s, on scenes from a different fleet. AlpaSim is not
deterministic, and the same model's TTC outcome differs between rollouts. Therefore, we average three
rollouts per scene. Both students lower the agent-ahead TTC infraction, by 7\% (Qwen-Drive) and 10\% (DriveVLA-W0),
significantly against the base (\cref{tab:nureasoning}). For Qwen-Drive the reduction is significant on all three TTC metrics against the base, and on two of three against a random-token control trained on the same data. DriveVLA-W0 beats its control on two TTC-infraction metrics and on at-fault collisions. The control does not differ significantly from the base on any metric. This suggests that the observed gain stems from attending to hazards represented in the model’s own spatiotemporal representation rather than from training on \textit{PAI-AV} images. Applying DriveVLA-W0's teacher live at inference gives the same TTC reduction as its distilled student ($-9\%$ vs.\ $-10\%$), and distillation retains the teacher's closed-loop benefit at no extra inference cost.

\subsection{Distillation versus inference-time steering}
\label{sec:exp:teacher}

\begin{table}[t]
  \caption{\textbf{Inference cost} on one A100, batch size 1. Qwen-Drive: 60 \textit{navtest} scenes. DriveVLA-W0: per planning call in the AlpaSim driver.}
  \centering
  \small
  \setlength{\tabcolsep}{6pt}
  \begin{tabular}{@{}lcc@{}}
    \toprule
    Latency per plan & Qwen-Drive & DriveVLA-W0 \\
    \midrule
    Base & 0.83\,s & 0.47\,s \\
    \textbf{\method{}} (LoRA merged) & \textbf{0.83\,s} & \textbf{0.47\,s} \\
    Teacher at inference & 1.75\,s ($2.1\times$) & 0.90\,s ($1.9\times$) \\
    \bottomrule
  \end{tabular}

  \label{tab:latency}
\end{table}

Although the teacher can reduce the knowing–doing gap through inference-time attention steering, distilling its behavior into a student offers two benefits. \emph{(i) Teacher inference incurs approximately twice the computational cost.} It must perform a perception-head or world-model pass, generate an initial plan, select the hazard tokens, and generate a second plan, corresponding to $2.1\times$ and $1.9\times$ the latency of a base plan (\cref{tab:latency}). The student merges its LoRA into the query and key projections and runs without additional latency, as presented in \cref{sec:method}. \emph{(ii) The teacher is not better.} In closed-loop evaluation, DriveVLA-W0's teacher applied live lowers the agent-ahead TTC infraction by 9\%, while the student lowers the infractions by 10\%. On \textit{navtest}, the student avoids slightly more collisions than the teacher ($-27 \pm 1\%$ against $-21\%$) and receives a higher \pdms{} ($+0.38$ against $+0.32$).

\section{Limitations}
\label{sec:limits}
\begin{itemize}
\item \textbf{A spatiotemporal head is required.} \method{} relies on a spatiotemporal head from which hazard tokens can be extracted. Future work could extend the approach to VLAs without a perception head or world model, for example, by training a hazard probe directly on the VLA’s internal features. A learned hazard probe could also eliminate the need for the current constant-velocity forecasting.  %

\item \textbf{Language consistency is not studied.} \method{} adapts only the action expert and leaves the VLM backbone frozen, meaning that the model's language output is unchanged. Future work could measure whether the improved actions are more consistent with the model's unchanged language output.

\end{itemize}

\section{Conclusion}
Driving VLAs may carry information about the hazards through their perception modules or world models, yet still plan trajectories that fail to avoid them, suggesting that their action experts do not sufficiently use this information. \method{} addresses this gap by using the model’s own spatiotemporal knowledge to guide training and distilling the resulting attention patterns into the action expert. Across two architecturally distinct VLAs and three benchmarks, \method{} reduces open-loop collisions by approximately one-quarter to one-third, generalizes zero-shot to a new vehicle, and reduces time-to-collision infractions in closed-loop evaluation. These gains require neither additional inference computation nor ground-truth labels.

\newpage
\section*{LLM Usage Statement}

Claude Opus~5.5 (Anthropic) assisted throughout this project. Under the authors' direction, the agent implemented experiment and analysis code and visualization scripts, submitted and monitored compute jobs, and computed statistics. The authors defined the research questions, methods and constraints, decided which experiments to run, and wrote the final text. Furthermore, the authors verified implementations through reproduction checks and inspection of intermediate outputs and visualizations, and reviewed, edited or approved all LLM-generated content. The LLM checked grammar and also drafted initial versions of some passages, which the authors substantially rewrote. The authors take full responsibility for the paper's content.

\section*{Acknowledgments}

We gratefully acknowledge the support of the Wallenberg AI, Autonomous Systems and Software Program (WASP), funded by the Knut and Alice Wallenberg Foundation. We also thank Vinnova for funding this research through the Strategic Vehicle Research and Innovation (FFI) program. The computations were enabled by the Berzelius supercomputer at the National Supercomputer Centre (NSC) at Linköping University.

{\small
\bibliographystyle{ieeenat_fullname}
\bibliography{main}
}

\clearpage
\onecolumn
\appendix
\section*{Appendix}

\section{Teacher design}
\label{app:teacher}

In the main text, \cref{sec:method} and \cref{fig:method} describe the components of \method{} shared by both VLAs. Here, we detail implementation differences arising from their distinct spatiotemporal representations.

\subsection{Qwen-Drive}
The teacher operates in three steps: (1) a trigger activates the teacher in data samples identified as unsafe from the model's spatiotemporal perception; (2) a hazard selection mechanism selects the hazard tokens; and (3) a self-check accepts the modified attention and trajectory targets only if they improve on the base plan.

\noindent\textbf{(1) Trigger.} First, a base plan is obtained from the frozen action expert. A \emph{conflict} occurs when (i) any corner of the planned ego bounding box ($t_{1:T}$) leaves its \textit{perceived} drivable area, or (ii) when the planned ego box collides with a vehicle \textit{detection}, extrapolated according to its estimated velocity. The model's perception predicts the failure its plan is about to commit.

With the intuition that drivers should attend to near-collision objects, we also define a \emph{near-conflict trigger} where the teacher is additionally triggered on \textit{near-conflict} scenarios (\cref{tab:teacher}). We define a \emph{hazard energy}, based on the model's explicit spatiotemporal knowledge. The hazard energy is non-zero already when the plan comes within a margin of the hazard object, described by

\begin{align}
\label{eq:energy}
E &= E_{\mathrm{drv}} + E_{\mathrm{col}}, \\
E_{\mathrm{drv}} &= \frac{1}{4T}\sum_{t=1}^{T}\sum_{q=1}^{4}\big[\, m_d - d(c_{t,q}) \,\big]_+^2, \\
\mu_{t,j} &= \Delta_{t,j}^{\top}\big(\Sigma^{\mathrm{ego}}_{t} + \Sigma_{j}\big)^{-1}\Delta_{t,j},
\qquad \Delta_{t,j} = p^{\mathrm{ego}}_{t} - p_{t,j}, \\
E_{\mathrm{col}} &= \frac{1}{T}\sum_{t=1}^{T}\sum_{j}\big[\, m_c - \mu_{t,j} \,\big]_+^2.
\end{align}

\noindent Here, \(t=1,\dots,T\) indexes the plan’s simulated time steps, and \(c_{t,q}\) denotes the coordinates of corner \(q\) of the ego vehicle at step \(t\), where \(q\in \{1, 2, 3, 4\}\). The function \(d(\cdot)\) gives the signed distance to the nearest non-drivable cell in the model’s perceived map (positive on the road). The drivable-area margin is \(m_d=0.3\,\text{m}\). The ego vehicle’s center is \(p^{\mathrm{ego}}_t\), and \(p_{t,j}\) is the center of detection \(j\), extrapolated using its estimated velocity. The matrix \(\Sigma = R(\psi)\,\mathrm{diag}\big((\ell/2)^2, (w/2)^2\big)R(\psi)^\top\) describes a vehicle as an ellipse, with length \(\ell\), width \(w\), and heading \(\psi\), and \(\mu_{t,j}\leq1\) indicates that the two vehicles overlap. The collision margin is \(m_c=1.5\). Finally, \([\cdot]_+ = \max(\cdot, 0)\), so \(E=0\) when the plan satisfies both margins. \

\noindent\textbf{(2) Hazard selection.} The trigger in (1) identifies conflict and near-conflict scenes from the dataset. The hazard selection mechanism identifies the hazard-relevant image tokens at \(t_0\). This part requires no forecast, but needs only current-frame detections. For each sample flagged by the trigger, we select detections in the driving \textit{corridor}, defined as the region 0--40\,m ahead and within \(\pm2.5\)\,m laterally. We project their bounding boxes onto the image tokens to obtain the hazard tokens \(H\). The attention of these hazard tokens is modified according to \cref{sec:method}.

\noindent\textbf{(3) Self-check.} We check the teacher’s attention-modified plan against the model’s explicit perception and accept it as a training target only if it introduces no new conflict, and at least halves the hazard energy of an existing conflict. We distill accepted samples with weight \(w=2\) (\cref{eq:loss}). For rejected samples, we use the frozen model’s base plan and attention, \((\bar A_b, \tau_b)\), as the target, anchoring the student to the base model with \(w=1\). The self-check is important: \cref{tab:teacher} shows how it reduces the number of introduced collisions significantly ($97\% \rightarrow 0\%$).

\begin{table}[H]
  \centering
  \small
  \setlength{\tabcolsep}{5pt}
\caption{\textbf{Qwen-Drive trigger variants (teacher)} evaluated on 1{,}923 \textit{navtest} scenes: 196 collisions, 227 off-road events, and 1{,}500 passing scenes. This is a teacher-only analysis; no student training is included. Entries are percentages of the 196 baseline collisions. \textit{Solved} denotes collisions removed, and \textit{New} denotes collisions introduced. \textit{Net} is \textit{New} minus \textit{Solved}. The results show the importance of the near-conflict trigger and the self-check.}
  \label{tab:teacher}
  \begin{tabular}{@{}lrrr@{\hspace{1em}}rrr@{}}
    \toprule
    & \multicolumn{3}{c}{Applied in every scene}
    & \multicolumn{3}{c}{Self-check-accepted scenes} \\
    \cmidrule(lr){2-4}\cmidrule(lr){5-7}
    Teacher design
    & Solved ($\uparrow$) & New ($\downarrow$) & Net ($\downarrow$)
    & Solved ($\uparrow$) & New ($\downarrow$) & Net ($\downarrow$) \\
    \midrule
     \textit{Conflict trigger}               & $45\%$ & $+97\%$  & $+52\%$ & $8\%$  & $0\%$   & $-8\%$  \\
    \textit{Near-conflict trigger} (\method{})
                                                  & $45\%$ & $+97\%$  & $+52\%$ & $12\%$ & $0\%$ & $\mathbf{-12\%}$ \\
    \bottomrule
  \end{tabular}
\end{table}

\subsection{DriveVLA-W0}
Because DriveVLA-W0 does not provide explicit bounding boxes, we cannot apply the \textit{trigger} or the \textit{self-check}. We use the hazard-selection mechanism described in \cref{sec:method} in the main text. The equal share rule (\cref{sec:method}) yields $g=38$, and a full sensitivity sweep is reported in \cref{tab:gainsweep}.

\begin{table}[H]
  \caption{\textbf{DriveVLA-W0 teacher gain, full training} (seed 0, same recipe; only the gain changes). We use $\times38$, DriveVLA-W0's equal-share gain (\cref{sec:method}), the same rule as Qwen-Drive's.}
  \centering
  \small
  \setlength{\tabcolsep}{15pt}
  \begin{tabular}{@{}l rrr@{}}
    \toprule
    & \multicolumn{3}{c}{\textit{navtest} (sensitivity analysis)} \\
    \cmidrule(lr){2-4}
    Gain & Collisions & TTC & $\Delta$\pdms{} \\
    \midrule
    base  & 225 & 608 & -- \\
    $\times10$ & 194 ($-$14\%) & 535 ($-$12\%) & $+$0.41 \\
    $\times30$ & 171 ($-$24\%) & 518 ($-$15\%) & $+$0.43 \\
    \textbf{$\times$38 (equal share)} & 166 ($-$26\%) & 502 ($-$17\%) & $+$0.50 \\
    $\times50$ & 163 ($-$28\%) & 493 ($-$19\%) & $+$0.57 \\
    $\times100$ & 149 ($-$34\%) & 502 ($-$17\%) & $+$0.10 \\
    \bottomrule
  \end{tabular}
  \label{tab:gainsweep}
\end{table}

\section{Sensitivity analysis: number of world-model tokens (DriveVLA-W0)}
\label{sec:supp:topk}
As described in \cref{sec:method}, DriveVLA-W0 defines the hazard tokens as the \(k\) current-frame world-model tokens receiving the most attention, where the default \(k\) selects 2\% of the image tokens. \cref{tab:topk} reports the analysis from \cref{sec:gap} across different values of \(k\). For every tested \(k\) from 1 to 58 (0.2–10\% of the image tokens), the selected tokens fall on the collision object 3.3–5.4 times more often than expected based on the object’s share of the image. This suggests that the world model has learned to attend more to dangerous objects. For this analysis, collisions are identified using ground-truth boxes.

Panel (b) of \cref{tab:topk} repeats a part of the sweep using the full downstream task: for each \(k\), we recalibrate the gain \(g\), train a student, and evaluate its performance. Neither sweep seeks to identify the optimal \(k\); both assess sensitivity to its choice. We chose \(k=2\%\) in advance and did not retune it based on this analysis of \textit{navtest}.

\begin{table}[H]
  \centering\small
  \caption{\textbf{Sensitivity Sweep over the number of world model tokens $k$} (172 \textit{navtest} at-fault collisions, 576 current-frame tokens). Bold: used in \method{}.}

  \textbf{(a) Teacher-side sensitivity sweep.} \emph{Top-$k$ tokens on hazard}: the fraction of the $k$ most-attended world-model tokens that lie on the hit object. \emph{Hazard's share of image}: the collision object's tokens as a fraction of all tokens, averaged over collisions. This is the expected fraction for $k$ randomly chosen tokens. \emph{“vs. chance”}: their ratio, e.g.\ $16.9\% / 4.3\% = 3.9\times$ at $k=11$.\\[2pt]

  \begin{tabular}{@{}r r r r r@{}}
    \toprule
    & top-$k$ tokens' & top-$k$ tokens & hazard's share & \\
    $k$ & share of image & on hazard & of image & vs.\ chance \\
    \midrule
    1  & 0.2\%  & 23.3\% & 4.3\% & 5.4$\times$ \\
    3  & 0.5\%  & 19.2\% & 4.3\% & 4.5$\times$ \\
    5  & 0.9\%  & 17.9\% & 4.3\% & 4.2$\times$ \\
    8  & 1.4\%  & 17.0\% & 4.3\% & 4.0$\times$ \\
    \textbf{11} & \textbf{1.9\%} & \textbf{16.9\%} & \textbf{4.3\%} & \textbf{3.9$\times$} \\
    16 & 2.8\%  & 17.2\% & 4.3\% & 4.0$\times$ \\
    22 & 3.8\%  & 17.0\% & 4.3\% & 4.0$\times$ \\
    33 & 5.7\%  & 16.1\% & 4.3\% & 3.8$\times$ \\
    44 & 7.6\%  & 15.3\% & 4.3\% & 3.6$\times$ \\
    58 & 10.1\% & 14.3\% & 4.3\% & 3.3$\times$ \\
    \bottomrule
  \end{tabular}

    \vspace{6pt}
    \textbf{(b) Training a student at different values of \textit{k}}. Note that the gain $g$ needs to be calibrated for each $k$.\\[2pt]
  \begin{tabular}{@{}rrr rrr @{}}
    \toprule
    & & & \multicolumn{3}{c}{\textit{navtest}} \\
    \cmidrule(lr){4-6}
    $k$ & tokens & $g$ & collisions (net) & TTC net & $\Delta$\pdms{} \\
    \midrule
    3  & 0.5\% & 172 & $-22\%$ & $-12\%$ & $+0.30$  \\
    5  & 0.9\% & 94  & $-21\%$ & $-12\%$ & $+0.23$ \\
    \textbf{11} & \textbf{1.9\%} & \textbf{38} & $-26\%$ & $-17\%$ & $+0.50$ \\
    22 & 3.8\% & 18  & $-23\%$ & $-19\%$ & $+0.42$  \\
    44 & 7.6\% & 8   & $-25\%$ & $-19\%$ & $+0.62$  \\
    \bottomrule
  \end{tabular}

  \label{tab:topk}
\end{table}

\section{Hazard vehicle speed analysis}
\label{sec:sup:speed}

To test whether \method{} only helps with hazards that need no forecasting, we split the base model's \textit{navtest} collisions by the ground-truth speed of the hit object at $t_0$ (\cref{tab:speed}). Ground truth is used only for this diagnosis. The analysis is not limited to static objects: 53 of Qwen-Drive's 193 collisions (DriveVLA-W0: 46 of 217) involve objects moving at $\geq3$\,m/s. \method{} solves them at a similar rate to static ones: 33\% vs.\ 38\% for Qwen-Drive and 28\% vs.\ 30\% for DriveVLA-W0, as means over 3 seeds.
The hardest subset is the moving objects whose current footprint the plan does not cross. Avoiding these requires anticipating where the object will be. \method{} still solves 17\% of them for Qwen-Drive and 21\% for DriveVLA-W0. For Qwen-Drive we also split by whether the model's own constant-velocity forecast hits its plan. The collisions it foresees are solved at 39\% and the others at 36\%.

\begin{table}[H]
\caption{\textbf{Hazard vehicle speed analysis.} Base collisions by the hit object's true speed at $t_0$ on navtest.
  \emph{Solved}: collisions without an at-fault collision after \method{}, mean $\pm$ std over 3 seeds. We bin the collisions whose object is present at $t_0$: 193/196 for Qwen-Drive and 217/225 for DriveVLA-W0. In the other 3 and 8, the object first appears 0.5--3.5\,s later and has no speed at $t_0$.}
  \centering
\begin{tabular}{@{}lrrrr@{}}
    \toprule
    & \multicolumn{2}{c}{Qwen-Drive} & \multicolumn{2}{c}{DriveVLA-W0} \\
    \cmidrule(lr){2-3}\cmidrule(l){4-5}
    Hit object at $t_0$ & Coll. & Solved & Coll. & Solved \\
    \midrule
    static ($<0.5$\,m/s)  & 92  & 38 $\pm$ 1\% & 119 & 30 $\pm$ 0\% \\
    slow (0.5--3\,m/s)    & 48  & 35 $\pm$ 5\% & 52  & 38 $\pm$ 3\% \\
    moving ($\geq3$\,m/s) & 53  & 33 $\pm$ 4\% & 46  & 28 $\pm$ 2\% \\
    all                   & 193 & 36 $\pm$ 2\% & 217 & 31 $\pm$ 1\% \\
    \midrule
    $\geq0.5$\,m/s, not through its $t_0$ footprint & 18 & 17 $\pm$ 6\% & 26 & 21 $\pm$ 2\% \\
    \bottomrule
\end{tabular}

  \label{tab:speed}
\end{table}

\section{Loss terms}
\label{app:loss}

\begin{table}[H]
  \caption{\textbf{Loss terms.} Same teacher and student, 2{,}000 steps.}
  \centering
  \small
  \setlength{\tabcolsep}{2.5pt}
  {\begin{tabular}{@{}lccc@{}}
    \toprule
    Loss & Collisions (net) & TTC (net) & $\Delta$\pdms{} \\
    \midrule
    \multicolumn{4}{@{}l}{\emph{(a) Qwen-Drive (\textit{navtest} 4\,s; base 196 / 546)}} \\
    trajectory + attention (3 seeds) & \pmstd{160}{5} ($-$18\%) & \pmstd{478}{10} ($-$13\%) & $+$\pmstd{0.39}{0.01} \\
    trajectory only & 161 ($-$18\%) & 472 ($-$14\%) & $+$0.36 \\
    \textbf{attention only (3 seeds)} & \textbf{\pmstd{139}{6}} ($-$29\%) & \textbf{\pmstd{411}{2}} ($-$25\%) & $+$\pmstd{0.43}{0.04} \\
    \midrule
    \multicolumn{4}{@{}l}{\emph{(b) DriveVLA-W0 (base 225 / 608)}} \\
    trajectory + attention & 174 ($-$23\%) & 499 ($-$18\%) & $-$0.26 \\
    \textbf{trajectory only} & \textbf{166} ($-$26\%) & \textbf{502} ($-$17\%) & $\mathbf{+0.50}$ \\
    attention only & 195 ($-$13\%) & 613 ($+$1\%) & $-$1.91 \\

    \bottomrule
  \end{tabular}}
  \label{tab:loss}
\end{table}

Accepted teacher frames receive weight \(w=2\); all others receive \(w=1\). Qwen-Drive uses \(\lambda_{\mathrm{att}}=10\) and \(\lambda_\tau=0\), while DriveVLA-W0 uses \(\lambda_{\mathrm{att}}=0\) and \(\lambda_\tau=1\). As shown in \cref{tab:loss}, the best distillation target differs between the two VLAs: Qwen-Drive learns most from the teacher’s attention, whereas attention-only matching damages DriveVLA-W0’s planner, for which trajectories are the better target.

To understand this difference, we examine why attention-only distillation is weaker on DriveVLA-W0. Its teacher is safe: across \textit{navtest} scenes, it fixes 55 collisions and introduces 11. But its attention is difficult to copy. On 300 \textit{navtest} scenes, the teacher shifts 23\,pp of the action expert’s attention onto the 11 selected tokens. The attention-only student shifts only about half as much, and directs just 5.2\% of attention to those tokens, compared with the teacher’s 24.3\%. Instead, it spreads attention over other current-frame tokens (+7.5\,pp, versus the teacher’s \(-9.3\)\,pp). As a result, its plans end up \(6\times\) farther from the teacher’s than those of the trajectory-only student, and it introduces 402 new off-road scenes, compared with 82.

DriveVLA-W0 may struggle to localize the hazard because it has no explicit representation of the selected tokens. They are simply the tokens its world model attends to, chosen anew in each scene. Qwen-Drive, by contrast, defines its hazard tokens using its own 3D detections, image tokens covered by bounding boxes in the driving corridor. Because the model represents these regions explicitly, the student can learn where they are. Consistent with this, attention matching moves Qwen-Drive’s plans only \(1.6\times\) as far from the teacher’s as trajectory matching does, compared with \(6.1\times\) for DriveVLA-W0. It also introduces no more new failures than trajectory matching: 12 versus 15 collisions and 14 versus 18 off-road scenes.

\section{Off-road failures}
\label{app:length}
In addition to addressing collisions, the Qwen-Drive teacher uses the model’s drivable-area map, as described in \cref{app:teacher}. The direct effect on off-road failures is modest: they decrease from 230 to \(208 \pm 3\) on \textit{navtest}. We therefore focus on collision outcomes when presenting the results in \cref{sec:exp}. Future work may investigate ways to further reduce off-road failures.

\section{Closed-loop details}
\textbf{Simulator variation.} Re-running the same model on the same scenes changes its TTC outcome in 8--9\% of the scenes between two rollouts and 13--16\% across three. We therefore average three rollouts per scene.

\textbf{AlpaSim nuPlan track.} On 1{,}475 reconstructed \textit{navtest} scenes with 5\,s rollouts, Qwen-Drive's NAVSIM
student passes as many scenes as the base (96.5\%; $+0.1$\pp{} [$-0.5$, $+0.6$]) and lowers the few TTC infractions (7$\to$4). This supports no regression in domain. Because the baseline has few collisions, there is limited room for improvement on the nuPlan track.

\section{nuReasoning protocol}

The official nuReasoning scorer flags the \textit{logged human trajectory} in work zones, and reports an 11.7\% collision-failure rate of the ground truth trajectories, almost entirely from static cones beside the lane. Agent collisions are unaffected: along the human trajectory, their rate is 0.2\%. For all evaluated models, we report only \textit{agent collisions} in all validation samples, but report PDM collisions and TTC only on frames where the human trajectory scores clean.

DriveVLA-W0 plans 4 s, while the official scorer extrapolates its predictions through a fifth second at constant velocity and yaw rate. As a result, DriveVLA-W0’s NPS is not comparable to Qwen-Drive’s.

\section{Rule-based braking}
\label{sec:supp:braking}

A simpler use of the model's own knowledge is to brake whenever it predicts a collision, without any training. We apply the self-check of \method{} (\cref{app:teacher}) to Qwen-Drive's base plan: detections (score $\geq0.3$) ahead of the ego, extrapolated at constant velocity, against the 4\,s plan. This flags 680 \textit{navtest} scenes. In a flagged scene, the plan keeps its path but its speed profile is replaced, and it is never faster than the base plan along the path. All other scenes keep the base plan. We test two rules (\cref{tab:supp:braking} and \cref{tab:supp:brakingB}):

\begin{itemize}
    \item \emph{Controller A, constant deceleration $D$}: we sweep $D\in\{1,\dots,8\}$\,m/s$^2$. NAVSIM's comfort bound is about $4$\,m/s$^2$.

    \item \emph{Controller B, stop before conflict}: the smallest constant deceleration that stops the ego a margin $d$ before the plan's position at the first predicted hit, capped at $D_{\max}$. If stopping in time would need more than $D_{\max}$, the ego brakes at $D_{\max}$ and stops where that allows. We sweep $d\in\{0,1,2,4,6,8\}$\,m and $D_{\max}\in\{4,8\}$\,m/s$^2$.
\end{itemize}

Both sweeps are selected on \textit{navtest} itself, which gives the braking controllers a test-set tuning advantage. Even so, the best setting of either rule stays well behind \method{}. Constant braking at 3\,m/s$^2$ reduces collisions by 20\% (\method{}: $29\%$) at a cost of $-0.78$ \pdms{} (\method{}: $+0.43$). The best stop rule ($d=8$\,m, $D_{\max}=4$\,m/s$^2$) reduces them by 12\% at $-0.75$.
However, they also lose progress in every flagged scene, including the false positives. Braking harder solves no more collisions, and above 4\,m/s$^2$ it violates the comfort bound in up to 158 scenes. The model's forecast is enough to know \emph{that} something is wrong. Acting well on it needs the plan to change in a scene-specific way, which a fixed rule cannot provide.

\begin{table}[H]
  \caption{\textbf{Controller A: constant deceleration} (navtest, 4\,s). Whenever Qwen-Drive's own forecasts flag a collision (680 scenes), its plan keeps its path but brakes at a constant deceleration. No deceleration comes close to \method{}: braking harder solves no more collisions, creates new ones, and breaks the comfort bound above 4\,m/s$^2$.}
  \centering
  \small
  \setlength{\tabcolsep}{3.2pt}
  \begin{tabular}{@{}l rrrr rr r r@{}}
    \toprule
    & \multicolumn{4}{c}{Collisions} & \multicolumn{2}{c}{TTC} & & \\
    \cmidrule(lr){2-5}\cmidrule(lr){6-7}
    Braking & count & net & solved & new & count & net & EC fails & $\Delta$\pdms{} \\
    \midrule
    none (base)        & 196 & --       & --  & --  & 546 & --       & 0   & -- \\
    1\,m/s$^2$         & 166 & $-15\%$  & 29\% & 14\% & 505 & $-8\%$  & 0   & $-$0.49 \\
    2\,m/s$^2$         & 160 & $-18\%$  & 33\% & 14\% & 501 & $-8\%$  & 0   & $-$0.69 \\
    3\,m/s$^2$         & \textbf{157} & $\mathbf{-20\%}$ & 34\% & 14\% & 493 & $-10\%$ & 0 & $-$0.78 \\
    4\,m/s$^2$         & 163 & $-17\%$  & 34\% & 17\% & 490 & $-10\%$ & 11  & $-$0.87 \\
    5\,m/s$^2$         & 165 & $-16\%$  & 34\% & 18\% & 487 & $-11\%$ & 38  & $-$0.92 \\
    6\,m/s$^2$         & 164 & $-16\%$  & 34\% & 18\% & 483 & $-12\%$ & 113 & $-$1.02 \\
    8\,m/s$^2$         & 167 & $-15\%$  & 34\% & 19\% & 486 & $-11\%$ & 158 & $-$1.10 \\
    \midrule
    \method{} (3 seeds) & \pmstd{139}{6} & $-29\%$ & 36\% & 7\% & \pmstd{411}{2} & $-25\%$ & -- & $+$0.43 \\
    \bottomrule
  \end{tabular}

  \label{tab:supp:braking}
\end{table}

\begin{table}[H]
  \caption{\textbf{Controller B, stop before conflict} (navtest, 4\,s). The smallest constant deceleration that stops the ego a margin $d$ before the predicted hit. We sweep $d\in\{0,1,2,4,6,8\}$\,m and $D_{\max}\in\{4,8\}$\,m/s$^2$.}
  \centering
  \small
  \begin{tabular}{@{}ll| rrrr rr r r@{}}
    \toprule
    & \multicolumn{5}{c}{Collisions} & \multicolumn{2}{c}{TTC} & & \\
    \cmidrule(lr){3-6}\cmidrule(lr){7-8}
    $d$ & $D_{max}$ & count & net & solved & new & count & net & EC fails & $\Delta$\pdms{} \\
    \midrule
    0\,m & 8\,m/s$^2$ & 186 & $-5\%$  & 31\% & 26\% & 514 & $-6\%$  & 4  & $-$0.59 \\
    1\,m & 8\,m/s$^2$ & 183 & $-7\%$  & 33\% & 26\% & 501 & $-8\%$  & 5  & $-$0.58 \\
    2\,m & 8\,m/s$^2$ & 183 & $-7\%$  & 33\% & 27\% & 498 & $-9\%$  & 5  & $-$0.61 \\
    4\,m & 8\,m/s$^2$ & 181 & $-8\%$  & 34\% & 26\% & 494 & $-10\%$ & 7  & $-$0.66 \\
    6\,m & 8\,m/s$^2$ & 173 & $-12\%$ & 34\% & 22\% & 495 & $-9\%$  & 16 & $-$0.71 \\
    8\,m & 8\,m/s$^2$ & 173 & $-12\%$ & 33\% & 21\% & 497 & $-9\%$  & 22 & $-$0.79 \\
    0\,m & 4\,m/s$^2$ & 186 & $-5\%$  & 31\% & 26\% & 514 & $-6\%$  & 3  & $-$0.59 \\
    1\,m & 4\,m/s$^2$ & 183 & $-7\%$  & 33\% & 26\% & 501 & $-8\%$  & 3  & $-$0.57 \\
    2\,m & 4\,m/s$^2$ & 183 & $-7\%$  & 33\% & 27\% & 498 & $-9\%$  & 3  & $-$0.61 \\
    4\,m & 4\,m/s$^2$ & 181 & $-8\%$  & 34\% & 26\% & 494 & $-10\%$ & 3  & $-$0.66 \\
    6\,m & 4\,m/s$^2$ & 173 & $-12\%$ & 34\% & 22\% & 495 & $-9\%$  & 3  & $-$0.69 \\
    8\,m & 4\,m/s$^2$ & \textbf{172} & $\mathbf{-12\%}$ & 33\% & 21\% & 495 & $-9\%$ & 4 & $-$0.75 \\
    \bottomrule

  \end{tabular}
  \label{tab:supp:brakingB}
\end{table}

\section{Own versus ground-truth hazard tokens.}
\label{app:gt}
We compare \method{} and the ground-truth-token control on the same \textit{navtest} scenes, averaging each scene's outcome over the three training seeds of each method. The main comparison is shown in \cref{tab:own} in the main text. Additional statistical details are reported in \cref{tab:gt}.

\begin{table}[h]
  \centering
  \small
  \setlength{\tabcolsep}{4pt}
  \begin{tabular}{@{}ll ccc@{}}
    \toprule
    & & \method{} & GT tokens & \method{} $-$ GT \\
    \midrule
    \multirow{3}{*}{4\,s} & Collisions ($\downarrow$) & $139\pm6$ & $153\pm8$ & $\mathbf{-14}$ [$-23$, $-5$] \\
    & TTC violations ($\downarrow$) & $411\pm2$ & $455\pm27$ & $\mathbf{-44}$ [$-61$, $-27$] \\
    & $\Delta$\pdms{} ($\uparrow$) & $+0.43\pm0.04$ & $+0.33\pm0.04$ & $+0.11$ [$-0.01$, $+0.23$] \\
    \midrule
    \multirow{3}{*}{5\,s} & Collisions ($\downarrow$) & $380\pm11$ & $409\pm7$ & $\mathbf{-28}$ [$-44$, $-12$] \\
    & TTC violations ($\downarrow$) & $841\pm17$ & $900\pm34$ & $\mathbf{-59}$ [$-80$, $-38$] \\
    & $\Delta$\pdms{} ($\uparrow$) & $+1.01\pm0.06$ & $+0.64\pm0.08$ & $\mathbf{+0.37}$ [$+0.20$, $+0.52$] \\
    \midrule
    \multicolumn{2}{@{}l}{Collisions solved / new (4\,s)} & 36\% / 7\% & 26\% / 4\% & \\
    \multicolumn{2}{@{}l}{Teacher accepted (training frames)} & 13--14\% & 8--9\% & \\
    \bottomrule
  \end{tabular}
  \caption{\textbf{Own versus ground-truth hazard tokens} (Qwen-Drive, \textit{navtest}, 12{,}146 scenes; base: 196 / 546 at 4\,s, 481 / 1{,}036 at 5\,s). Both use the same trigger, gain and self-check; only the source of the hazard tokens differs. First two columns: mean $\pm$ std over 3 training seeds. Last column: paired difference on the same scenes, each scene's outcome averaged over the 3 seeds of each method, with a 95\% bootstrap interval over scenes. Bold: the interval excludes 0.}
  \label{tab:gt}
\end{table}

\end{document}